\documentclass[letterpaper]{article} 
\usepackage{aaai2027}  
\usepackage[hyphens]{url}  
\usepackage{graphicx} 
\usepackage{amsmath}
\usepackage{bm}
\usepackage{natbib}  
\usepackage{caption} 
\usepackage{algorithm}
\usepackage{algorithmic}

\usepackage{newfloat}
\usepackage{listings}
\DeclareCaptionStyle{ruled}{labelfont=normalfont,labelsep=colon,strut=off} 
\floatstyle{ruled}
\newfloat{listing}{tb}{lst}{}
\floatname{listing}{Listing}

\usepackage{booktabs}
\usepackage{colortbl}
\definecolor{tabfourth}{rgb}{1, 0.7, 0.7}
\definecolor{tabthird}{rgb}{1, 0.85, 0.7}
\definecolor{tabsecond}{rgb}{1, 1, 0.7}
\definecolor{tabfirst}{rgb}{0.7, 1, 0.7}

\title{Physically Based Neural Inverse Rendering for Reflectance-Aware\\ Non-Line-of-Sight Reconstruction}
\author{
    Ziheng Wang, Qilin Sun\thanks{Corresponding Author}
}
\affiliations{
    The Chinese University of Hong Kong, Shenzhen\\
    zihengwang3@link.cuhk.edu.cn, sunqilin@cuhk.edu.cn
}

\begin{document}

\maketitle
\newcommand{\shensy}[1]{{\color{magenta}{[Siyuan: #1]}}}
\newcommand{\ziheng}[1]{{\color{blue}{[Ziheng: #1]}}}
\newcommand{\todo}[1]{{\color{red}{[TODO: #1]}}}
\newcommand{\cn}[1]{#1}

\newcommand{\bv}[1]{\mathbf{#1}}
\newcommand{\bx}{\mathbf{x}}          
\newcommand{\bvpos}{\mathbf{v}}       
\newcommand{\bxt}{\tilde{\mathbf{x}}} 
\newcommand{\bvpost}{\tilde{\mathbf{v}}} 
\newcommand{\bOmega}{\bm{\Omega}}     
\newcommand{\etal}{et al.}
\newcommand{\norm}{\mathbf{n}}
\newcommand{\half}{\mathbf{h}}
\newcommand{\bomega}{\bm{\omega}}
\newcommand{\mcH}{\mathcal{H}}
\newcommand{\mcL}{\mathcal{L}} 
\newcommand{\mcS}{\mathcal{S}} 
\newcommand{\recon}{\mathcal{R}}          
\newcommand{\mbx}{\mathbf{x}}
\newcommand{\illup}{\mathbf{x}_{l}}
\newcommand{\sensp}{\mathbf{x}_{s}}
\newcommand{\hiddp}{\mathbf{x}_{h}}
\newcommand{\phasor}{\mathcal{P}}
\newcommand{\fourierphasor}{\widehat{\mathcal{P}}}
\newcommand{\bbeta}{\bm{\beta}} 
\newcommand{\relayp}{\mathbf{x}'} 
\begin{abstract}
A transient non-line-of-sight (NLOS) measurement encodes both the geometry and the reflectance properties of a hidden scene. Existing NLOS reconstruction methods, however, collapse reflectance into an isotropic intensity volume. In this work, we propose a neural inverse rendering framework that recasts NLOS imaging as a reflectance-recovery problem without any change to the capture hardware. We formulate this reconstruction problem in both the real and the virtual wave domains by using a physics-based inversion method as an initialization, and refining this initialization with a neural scene representation that predicts additional reflectance parameters. To optimize these parameters, we introduce a physically based differentiable transient rendering pipeline in NLOS space. Experiments on synthetic and real datasets show that our method improves reconstruction quality and recovers interpretable reflectance maps beyond geometry alone.
\end{abstract}
\section{Introduction}
\label{sec:intro}
The appearance of the visible world is shaped not by geometry alone, but also by how surfaces redirect incident light. Under the same illumination, a polished metal sphere produces sharp highlights, whereas a rough wall scatters light into a broad and diffuse response. The same principle also governs light outside our direct line of sight: light may leave the observer's field of view, interact with hidden objects with complex geometries and reflectances, and return to the visible surface before being detected. Recovering a hidden scene therefore requires inverting where light came from and, more importantly, how hidden surfaces reflected it.
\begin{figure}[t]
\centering 
\includegraphics[width=\linewidth]{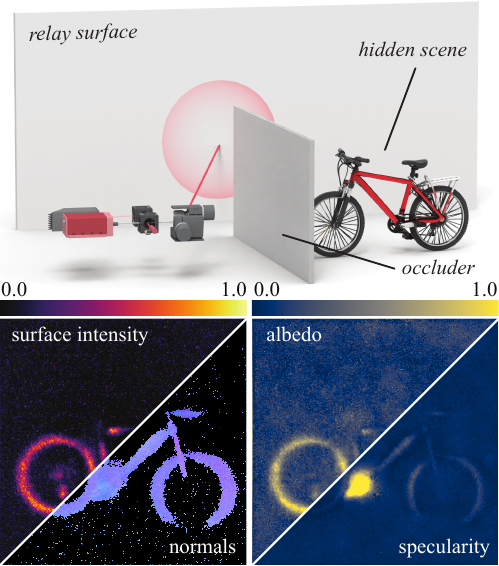}
\caption{Top: a typical NLOS imaging setup capturing indirect, time-resolved light transport. Bottom: (left) Existing NLOS reconstruction methods typically recover only intensity maps or geometry. (right) Our method further reconstructs reflectance properties of the hidden scene.}
\label{fig:teaser}
\end{figure}

Time-resolved non-line-of-sight (NLOS) imaging systems~\cite{velten2012NC,buttafava2015non,nam2021NC} probe this hidden light transport by actively illuminating a visible relay surface and measuring the transient response of indirect light, as shown in Figure~\ref{fig:teaser}. Over the past decade, NLOS imaging has made substantial progress in consumer and wearable sensing~\cite{somasundaram2026imaging}, autonomous driving~\cite{du2026xnlos}, and has also been extended to non-optical modalities~\cite{lindell2019acoustic}. However, a transient measurement is only a boundary response of a much higher-dimensional transport process. It records photon arrival times on the relay surface instead of the full distribution of paths, directions, and surface interactions inside the hidden scene. This missing information makes recovering hidden reflectance a severely ill-posed problem.

Existing physics-based NLOS methods usually make this ambiguity tractable by either simplifying the hidden light transport model or considering a spatially invariant reflectance. 
Geometric methods typically invert transient measurements into scalar volumes~\cite{velten2012NC, arellano2017fast,otoole2018LCT}, or normal estimates~\cite{young2020non} under Lambertian or isotropic scattering assumptions. Wave-based methods, such as phasor field imaging~\cite{liu2019PF}, treat the relay wall as a virtual aperture and focus the measured signal into the hidden scene using wave propagation operators such as Rayleigh-Sommerfeld diffraction (RSD)~\cite{liu2020rsd}. Although these two models differ in their scene representation and inverse operator, they only recover hidden geometry or scalar response fields from boundary measurements. 
Surface-based methods~\cite{xin2019theory, tsai2019beyond, iseringhausen2020nlos} further improve geometric reconstruction by modeling normals, visibility, or non-Lambertian transport, but their objective remains geometry reconstruction under a spatially invariant reflectance model rather than spatially varying reflectance properties.

In this work, we treat hidden reflectance as a reconstruction target, which existing methods are not designed to recover: data-driven, end-to-end operators transfer poorly from simulation to real captures since they are not physically constrained; physics-based inversions are robust but assume an isotropic scatterer at every hidden point, resulting noises in background and discarding cues such as the spatial gradient of the transients that could reveal surface reflectance. We first derive a directional phasor field inverse operator that provides hidden intensity and normals, and use these to initialize a neural scene representation whose geometry is subsequently fixed. We then optimize spatially varying diffuse albedo, specular weight, and roughness using a physically based differentiable transient renderer formulated in both the real and virtual wave domains. Experiments on synthetic and real measurements show that our method improves hidden scene reconstruction and recovers spatially varying, interpretable material maps.

In summary, our contributions are as follows:
\begin{itemize}
\item We identify the information loss inherent to scalar NLOS inverse operators and, to our knowledge, are the first to recover spatially varying non-Lambertian reflectance, including diffuse albedo, specular weight, and roughness, from time-resolved, indirect transient measurements.
\item We introduce a differentiable transient rendering framework that models NLOS light transport under both real pulsed and virtual wave illumination, enabling gradient-based optimization of reflectance parameters.
\item We evaluate our method on both synthetic and real NLOS datasets, demonstrating improved reconstruction quality and recovery of interpretable reflectance maps.
\end{itemize}

\section{Related Work}
\label{sec:related}

\paragraph{Optimization-based NLOS methods} reconstruct hidden scenes by iteratively rendering transients from an estimated scene representation and updating the scene parameters to match the captured measurements. In contrast to direct inverse operators that rely on a fixed backprojection or wave-propagation model, these methods use the forward transient formation process as an explicit constraint, enabling reconstruction under more physically accurate imaging models. Tsai et al.~\shortcite{tsai2019beyond} move beyond volumetric albedo reconstruction by optimizing an explicit surface representation, showing that transient fitting can recover detailed hidden geometry while accounting for surface reflectance. Iseringhausen and Hullin~\shortcite{iseringhausen2020nlos} further formulate NLOS reconstruction with an efficient transient renderer for three-bounce light transport, producing solutions that are consistent with a physically based forward model. Plack et al.~\shortcite{plack2023fast} accelerate this line of work with a fast differentiable transient renderer, making gradient-based NLOS reconstruction practical for more flexible scene representations and sensing setups. Choi et al.~\shortcite{choi2023self} combine phasor field volumetric reconstruction with differentiable transient rendering to recover geometry and albedo while jointly self-calibrating reconstruction parameters and the laser-sensor response.

Our work differs in how hidden reflectance is modeled and used during optimization. Existing optimization-based NLOS methods use material-dependent models only as a means to improve surface reconstruction or to estimate system parameter. In contrast, we treat spatially varying reflectance as a reconstruction target. Our neural scene representation jointly estimates density, normals, and BRDF parameters, which are optimized through differentiable transient rendering.

\paragraph{Neural inverse rendering} recovers geometry and materials from observations~\cite{jin2023tensoir, liu2023nero, wu2025pbrnerf}. It has recently been extended to time-resolved measurements, which provide additional constraints by encoding the arrival time of light and its interaction with the scene.
Based on time-resolved measurements and differentiable transient volume rendering, TransientNeRF~\cite{malik2023transientnerf} achieves improved geometry reconstruction from sparse viewpoints.
Moving beyond static scene reconstruction, Malik et al.~\shortcite{malik2024flying} use a neural field to model the time-resolved radiance observed in multi-view transient videos, enabling novel view visualization of propagating light.
More recently, Malik et al.~\shortcite{malik2025neural} use a physically based light transport model and neural radiance caching to recover both geometry and materials while accounting for direct and indirect illumination in time-resolved measurements.

Neural representations have also been explored in NLOS space. NeTF~\cite{shen2021NeTF} represents hidden scenes using neural transient fields measured over spherical wavefronts. NLOS-NeuS~\cite{fujimura2023nlosneus} extends this idea to neural implicit surfaces by introducing a signed distance field representation and additional constraints for learning correct hidden surfaces from NLOS transients. However, these methods still rely on simplified transient formation models and optimize neural representations from scratch; so the resulting optimization is ill-conditioned and sensitive to measurement noise, particularly for real captures. In contrast, we initialize geometry and normals with a physics-based inverse operator, which conditions the subsequent optimization and makes reflectance recovery tractable on real captures.

\begin{figure}[t]
\centering 
\includegraphics[width=\linewidth]{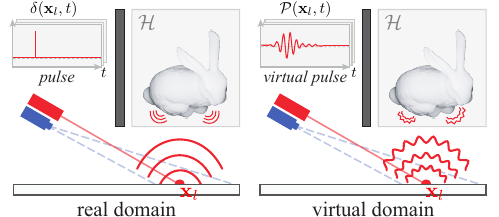}
\caption{Two models of transient NLOS measurements. \textbf{Left}: a physical Dirac pulse probes the hidden scene and produces a real-domain impulse response governed by time-of-flight light transport. \textbf{Right}: the same impulse response can be computationally re-illuminated by a complex virtual wave packet, yielding a phasor field response that can be imaged using wave optics operators.}
\label{fig:two_models}
\end{figure}

\section{Problem Formulation}
\label{sec:formulation}

We consider an active transient NLOS setup where a source illuminates a point $\illup\in\mcL$ on a visible relay surface with an ideal Dirac pulse, and a time-resolved detector measures the returning signal at a relay point $\sensp\in\mcS$ (Figure~\ref{fig:two_models}, left). The hidden space is denoted by $\mcH$. Following Liu et al.~\shortcite{liu2019PF}, we write the measured transient as
{\small
\begin{equation}
    H(\illup\to\sensp,t),
\end{equation}
}
which is the impulse response of the hidden scene describing the time-resolved light transport from the illumination point $\illup$ to the hidden scene and back to the sensing point $\sensp$.

\subsection{Phasor Field NLOS Imaging}
The insight of phasor field imaging is that, once the impulse response $H$ is measured, an arbitrary illumination pulse can be applied computationally (Figure~\ref{fig:two_models}, right). The phasor field model is important in NLOS imaging since it does not need an explicit, simplified forward model, such as the one introduced by O'Toole et al.~\shortcite{otoole2018LCT}, to set up the inverse problem.

Given a virtual input phasor field $\phasor(\illup,t)$ emitted from the source aperture, the corresponding virtual response at the sensor aperture is
{\small
\begin{equation}
    \phasor(\sensp,t)
    =
    \iint_{\mcL}
    \left[
    \phasor(\illup,t)
    \ast
    H(\illup\to\sensp,t)
    \right]
    \mathrm{d}\illup ,
    \label{eq:phasor_virtual_response}
\end{equation}
}
where $\ast$ denotes convolution in time. In practice, $\phasor$ is often chosen as a windowed sinusoidal wave packet, so the virtual response $\phasor(\sensp,t) $ carries both amplitude and phase. The phasor field reconstruction can be written as
{\small
\begin{equation}
    I(\hiddp) = \Phi\!\left(\phasor(\sensp,t)\right),
\end{equation}
}
where $\Phi$ is a chosen line-of-sight (LOS) imaging operator. In a non-confocal setup, where the illumination is fixed at a single relay point and the detector scans over a virtual camera aperture on the relay wall, we use wave propagation models, such as Rayleigh-Sommerfeld diffraction (RSD), as $\Phi$ to image the hidden scene.

For the confocal setting, where $\relayp=\illup=\sensp$, the phasor field imaging operator can be implemented as a backprojection derived from a virtual focusing lens. We write $H(\relayp,t)=H(\relayp\to\relayp,t)$ and first form the virtual response
{\small
\begin{equation}
\phasor(\relayp,t)
=
\phasor(t)\ast H(\relayp,t),
\label{eq:phasor_virtual_wave_response}
\end{equation}
}
with its Fourier transform $\fourierphasor(\relayp, \Omega)$. In the phasor field formulation, focusing at a hidden point $\hiddp$ corresponds to applying the phase shift induced by the two-way virtual propagation distance. Therefore, following Liu et al.~\shortcite{liu2019PF}, the confocal phasor field focusing can be written as
{\small
\begin{equation}
I\left(\hiddp\right)
=
\int_{-\infty}^{\infty} \iint_{\mcS} \frac{e^{i \Omega\frac{2r}{c}}}{r^2} \fourierphasor\left(\mathbf{x}', \Omega\right) \mathrm{d} \relayp \frac{\mathrm{d} \Omega}{2 \pi},
\label{eq:phasor_confocal_bp}
\end{equation}
}
where $r=\|\hiddp-\relayp\|$ is the distance between a hidden position $\hiddp$ and a position $\relayp$ on the relay surface.

This also clarifies the role of inverse operators in our framework. Because this scalar model collapses directional reflectance into an isotropic volume, we treat its output as a geometry and intensity initialization for the inverse rendering stage that follows.
\begin{figure*}[t]
\centering
\includegraphics[width=\textwidth]{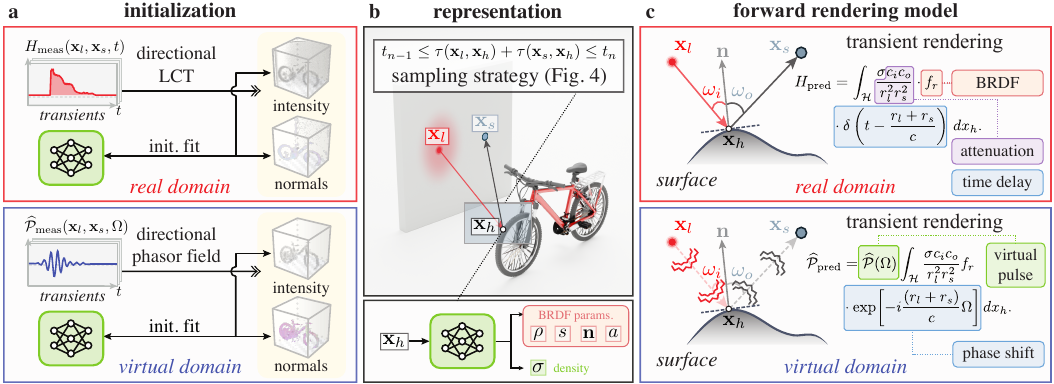}
\caption{Overview of our pipeline, shown for the confocal setting in both the real ({\color{red}red}) and the virtual ({\color{blue}blue}) domain. \textbf{(a)} A directional inverse operator reconstructs hidden intensity and normals as a geometric initialization. \textbf{(b)} A material network predicts spatially varying BRDF parameters on this frozen initialization. \textbf{(c)} Both domains share the same BRDF and attenuation terms and differ only in how light propagates: as a delay in the real domain, as a phase shift in the virtual domain.}
\label{fig:pipeline}
\end{figure*}

\section{Method}
\label{sec:method}

We focus on the confocal setting, in which the point spread function (PSF) is shift-invariant, admitting an inverse operator that recovers both an initial hidden intensity volume and its normals (Figure~\ref{fig:pipeline}\textbf{a}). The subsequent inverse rendering keeps the intensity and normals fixed, and optimizes a reflectance-aware neural scene representation (Figure~\ref{fig:pipeline}\textbf{b}) through differentiable transient rendering (Figure~\ref{fig:pipeline}\textbf{c}).

\subsection{Directional Phasor Field Confocal Camera}
\label{subsec:dpfcc}

In the virtual domain, we extend the phasor field confocal focusing model in Equation~\eqref{eq:phasor_confocal_bp} to a directional camera by replacing the scalar phasor kernel with directional kernels that image the normal vectors of each point in the hidden scene:
{\small
\begin{equation}
    \widetilde{\mathbf{D}}\left(\hiddp\right)
    =
    \int\limits_{-\infty}^{\infty}
    \iint\limits_{\mcS}
    \frac{
    e^{i \Omega \frac{2r}{c}}
    }{r^2}
    \mathbf{q}\left(\relayp,\hiddp\right)
    \fourierphasor\left(\relayp,\Omega\right)
    \text{d}\relayp
    \frac{\text{d}\Omega}{2\pi},
    \label{eq:directional_phasor_camera}
\end{equation}
}
where $\mathbf{q}\left(\relayp,\hiddp\right) = \frac{\relayp - \hiddp}{\|\relayp - \hiddp\|}$ is the unit vector from $\hiddp$ toward $\relayp$, which steers the focusing kernel so that the camera images the surface normal at $\hiddp$. In practice, we use $r^4$ instead of $1/r^2$ to compensate more strongly than RSD for the round-trip attenuation of surfaces far from the relay wall. 

However, $\widetilde{\mathbf{D}}$ still carries the phase of the virtual wave packet, so its sign, and hence the orientation of the vector, is undetermined. We resolve this by aligning it with the phase of the scalar phasor reconstruction at the same hidden point and keeping the real part:
{\small
\begin{equation}
    \mathbf D(\hiddp)
    =
    \operatorname{Re}\left[
    \widetilde{\mathbf D}(\hiddp)
    \frac{\overline{I(\hiddp)}}
    {|I(\hiddp)|+\epsilon}
    \right].
    \label{eq:directional_phasor_phase_alignment}
\end{equation}
}
The camera finally produces a scalar intensity $\sigma$ and a normal vector $\mathbf{n}$ for each position $\hiddp$ in the NLOS space:
{\small
\begin{equation}
    \sigma(\hiddp)=\|\mathbf{D}(\hiddp)\|_2,
    \qquad
    \mathbf n(\hiddp)
    =\frac{\mathbf{D}(\hiddp)}{\|\mathbf{D}(\hiddp)\|_2+\epsilon}.
    \label{eq:dpf_initialization}
\end{equation}
}
This directional camera can be implemented using the efficient solver introduced by Young et al.~\shortcite{young2020non}. In the real domain, the virtual illumination reduces to a Dirac pulse, and the model reduces to the directional light-cone transform (DLCT)~\cite{young2020non}.
\subsection{Physically Based Transient Rendering in NLOS Space}
\label{subsec:method_transient_rendering}
\paragraph{Hidden scene representation.}
We represent the NLOS space using separate hash encodings~\cite{muller2022ngp} for geometry and material. The geometry network $\mathcal{G}_{\theta}$ predicts density $\sigma$, a surface normal vector $\norm$, and a geometric feature $\mathbf z^{\text{geom}}$ for each hidden position $\hiddp$. The material network $\mathcal{M}_{\phi}$ takes $\mathbf z^{\text{geom}}$ as an additional input and predicts the spatially varying reflectance parameters:
{\small
\begin{equation}
    (\sigma, \norm, \mathbf z^{\text{geom}}) = \mathcal{G}_{\theta}(\hiddp),\quad
    \left(\rho, s, a\right) = \mathcal{M}_{\phi}(\hiddp, \mathbf z^{\text{geom}}),
\label{eq:method_field}
\end{equation}
}
where $\rho$ is the diffuse albedo, $s$ is the specular weight, and $a$ is the roughness. 
\paragraph{Transient rendering.}
We model a single interaction with the hidden scene and do not trace inter-reflections within the hidden space $\mcH$. Let $\phasor(t)$ be the virtual illumination with temporal Fourier transform $\widehat{\phasor}(\Omega)$. Writing $r_l=\|\hiddp-\illup\|$ and $r_s=\|\hiddp-\sensp\|$, the predicted virtual response is
{\small
\begin{equation}
\begin{aligned}
    \widehat{\phasor}_{\text{pred}}
    (\illup, \sensp,\Omega)
    &=\widehat{\phasor}(\Omega)
      \int_{\mcH}
      \frac{\sigma(\hiddp) c_i(\hiddp) c_o(\hiddp)}
      {r_l^2r_s^2}\\
    &\cdot f_r\cdot
      \exp\!\left(-i\Omega\frac{r_l+r_s}{c}\right)
      \,\text d\hiddp .
\end{aligned}
\label{eq:method_virtual_rendering}
\end{equation}
}

The factors $c_i=[\mathbf n^\top\bomega_i]_+$ and $c_o=[\mathbf n^\top\bomega_o]_+$ are the incident and outgoing cosine terms at the hidden surface, and the reflectance term $f_r(\bomega_i,\bomega_o,\hiddp)$ is evaluated using a Lambertian-GGX microfacet model~\cite{walter2007ggx} parameterized by the predicted $\rho\text{, }s\text{, }a$, and $\norm$. Finally, $\exp(-i\Omega\tau)$ converts the path time of flight $\tau=(r_l+r_s)/c$ into a propagation phase in the virtual domain.

The real domain transient rendering equation (Figure~\ref{fig:pipeline}\textbf{c}, top) is the special case obtained by setting the virtual illumination to $\phasor(t)=\delta(t)$, whose Fourier transform is $\widehat{\phasor}(\Omega)=1$. 

\begin{figure}[t]
\centering
\includegraphics[width=\linewidth]{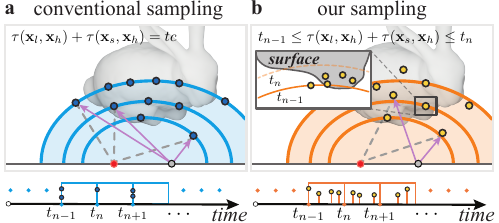}
\caption{Transient sampling. \textbf{(a)} Conventional strategies place all samples on the single hemisphere corresponding to the bin center, so a bin receives energy only from an infinitesimally thin shell. \textbf{(b)} We sample the shell of finite thickness spanned by $[t_{n-1}, t_n]$, compute a continuous arrival time per sample, and splat it linearly onto the two neighboring bins.}
\label{fig:sampling}
\end{figure}

\paragraph{Sampling continuous arrival times.}
Previous differentiable rendering based methods, such as NeTF~\cite{shen2021NeTF} and NLOS-NeuS~\cite{fujimura2023nlosneus}, convert each temporal bin to a propagation radius and sample hidden positions only on the corresponding hemisphere (Figure~\ref{fig:sampling}\textbf{a}). This inherently assumes that the intensity recorded in a bin originates from an infinitesimally thin spherical surface. However, a time-resolved single photon detector assigns every detected photon to a histogram bin according to its time of flight. The intensity of the $n$-th bin is
{\small
\begin{equation}
    H_n=\int_{t_n}^{t_{n+1}} H(t)\,\text{d}t.
\end{equation}
}

Consequently, under the confocal setting, this interval corresponds to a hemispherical shell with finite radial thickness, $ct_n\leq 2r<ct_{n+1}$. To simulate a more realistic detection process (Figure~\ref{fig:sampling}\textbf{b}), we sample spatial points from the initialized intensity volume, calculate each point's continuous bin coordinate $\xi=\tau/\Delta t$, and splat its contribution to the two neighboring bins $j\in\{\lfloor\xi\rfloor, \lfloor\xi\rfloor +1\}$ with factor $1-|j-\xi|$.

\begin{figure*}[t]
\centering 
\includegraphics[width=\textwidth]{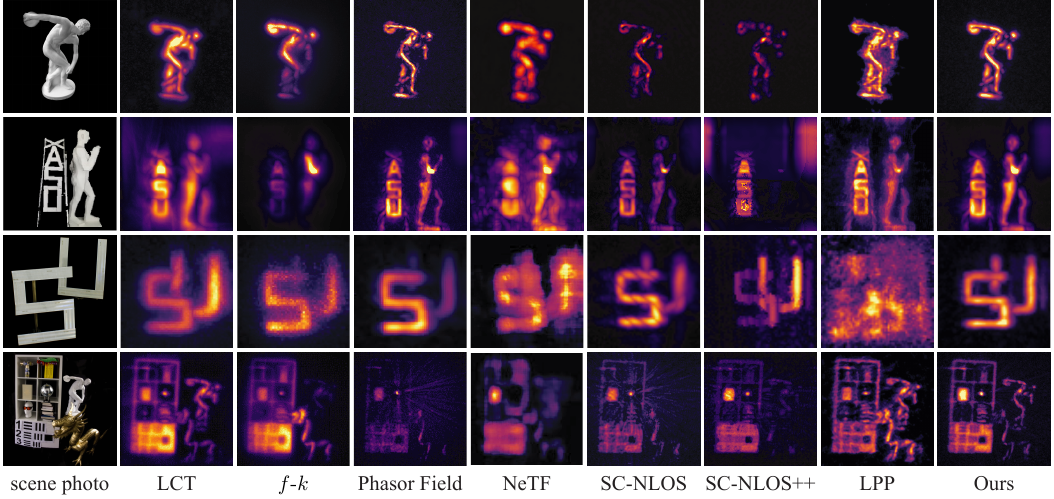}
\caption{Geometry reconstruction comparison on captured NLOS scenes. Columns compare the scene photograph and all baselines. Rows, top to bottom: \textsc{Statue}, \textsc{Mannequin \& Letters}, \textsc{``SU''}, and \textsc{$f$-$k$ Teaser}. Each map is the intensity integrated along depth and normalized independently. Our directional phasor field camera produces sharper boundaries and more balanced intensities over depth than physics-based reconstruction methods, and remains stable on scenes where the optimization- and learning-based baselines fail.}
\label{fig:results}
\end{figure*}

\begin{figure}[t]
\centering 
\includegraphics[width=\linewidth]{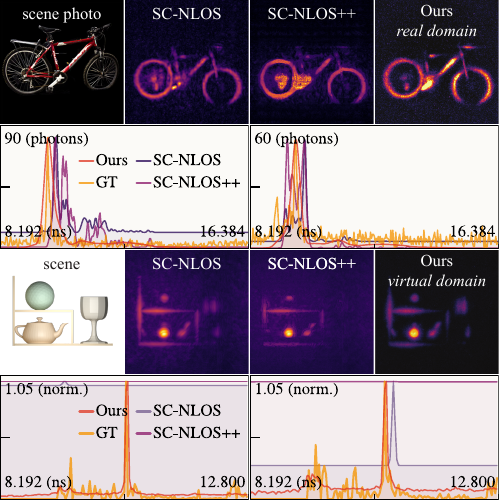}
\caption{Comparisons of intensity maps and randomly selected transient histograms after optimization.}
\label{fig:ablation}
\end{figure}

\begin{figure*}[t]
\centering 
\includegraphics[width=\textwidth]{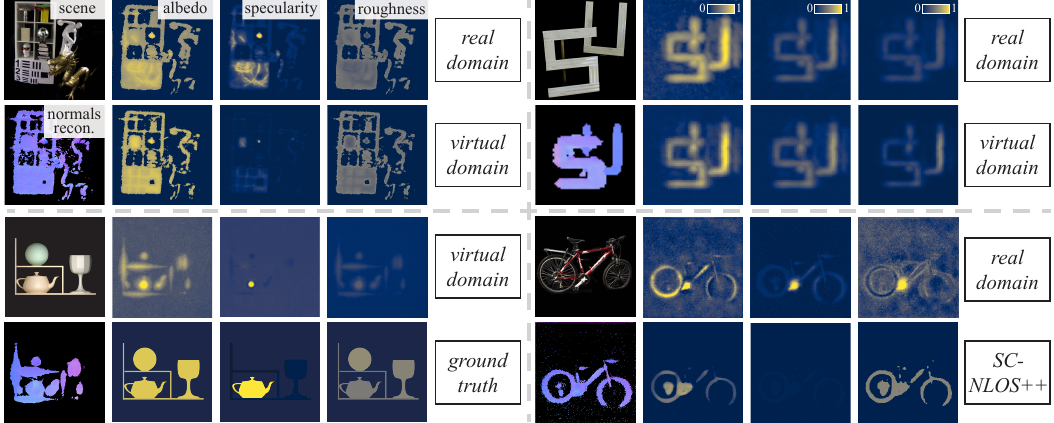}
\caption{Recovered spatially varying reflectance. \textbf{Top left}: \textsc{$f$-$k$ Teaser}; \textbf{Top right}: \textsc{``SU''}, each in the real and the virtual domain. \textbf{Bottom left}: synthetic scene against ground truth. \textbf{Bottom right}: \textsc{Bike}, compared with SC-NLOS++.}
\label{fig:materials}
\end{figure*}
\subsection{Neural Inverse Rendering}
\label{subsec:method_inverse_rendering}

We further combine our neural representation with inverse rendering to recover spatially varying reflectance on the geometric support provided by the directional phasor field camera (Section~\ref{subsec:dpfcc}). We first fit $\mathcal{G}_{\theta}$ to $(\sigma,\norm)$ from Equation~\eqref{eq:dpf_initialization}, and then fix this geometry network. The material network $\mathcal{M}_{\phi}$ is optimized through the differentiable renderer above.

Let $\mathcal{Y}_{\text{pred}}(\cdot)$ and $\mathcal{Y}_{\text{meas}}(\cdot)$ denote the rendered and measured transients in the selected domain: $H(\cdot, t)$ in the real domain, or $\widehat{\phasor}(\cdot, \Omega)$ in the virtual domain. We optimize the scene representation by minimizing:
{\small
\begin{equation}
    \mathcal{L}
    =
    \sum_{\relayp}
    \left\|
    \mathcal{Y}_{\text{pred}}(\relayp)-
    \mathcal{Y}_{\text{meas}}(\relayp)
    \right\|^2
    +\lambda_{\mathcal R}\mathcal{R}(\mathcal{M}_{\phi}),
    \label{eq:method_inverse_objective}
\end{equation}
}
where $\mathcal{R}$ denotes regularization including smoothness of the diffuse albedo $\rho$ and the specular weight $s$. We first optimize $\rho$ using diffuse transport, and then enable the GGX parameters $s$ and $a$. This stabilizes the albedo estimate before high-intensity responses can be absorbed by the specular lobe.

For visualization, we use the optimized reflectance parameters to calculate a surface intensity map
{\small
\begin{equation}
    I_{\text{surface}}(\hiddp)
    =
    \sigma(\hiddp)
    \left[(1-s(\hiddp))\rho(\hiddp)+s(\hiddp)\right],
    \label{eq:method_visualization_maps}
\end{equation}
}
which exposes the recovered reflectance variation while retaining the initialized geometry. Because a background point's optimized reflectance contributes nothing to $I_{\text{surface}}$, the reflectance parameters also act as a background filter.

\section{Experiments}
\label{sec:experiments}

We evaluate our method in three aspects: (i) geometry initialization, (ii) recovery of spatially varying reflectance properties, and (iii) transient rendering from the optimized NLOS scene. We use conventional image metrics PSNR, SSIM, and LPIPS~\cite{zhang2018lpips} to evaluate the surface intensity map, and transient intersection-over-union (T-IoU)~\cite{malik2024flying}, root mean square error (RMSE), and mean absolute error (MAE) computed between transient volumes.

\paragraph{Datasets.}
For captured data, we use public confocal measurements from the LCT~\cite{otoole2018LCT}, $f$-$k$~\cite{lindell2019fk}, and NLOST~\cite{li2023nlost} datasets. The scenes in our evaluation include \textsc{Statue}, \textsc{Mannequin \& Letters}, \textsc{``SU''}, \textsc{$f$-$k$ Teaser}, and \textsc{Bike}, covering isolated objects, thin structures, and spatially varying reflectance. We additionally render a synthetic scene using mitransient~\cite{royo2025mitransient} containing a teapot, sphere, and glass objects. This scene provides ground truth intensity, material maps, and transients, which are therefore used for quantitative evaluation. 

\paragraph{Baselines.}
We compare geometry reconstruction against three families: the physics-based inversions LCT~\cite{otoole2018LCT}, $f$-$k$ migration~\cite{lindell2019fk}, and Phasor Field~\cite{liu2019PF}; the optimization-based methods NeTF~\cite{shen2021NeTF} and SC-NLOS~\cite{choi2023self}; and the data-driven end-to-end method LPP~\cite{sun2025generalizable}. For reflectance recovery no published baseline exists, so we implement SC-NLOS++, an extension of SC-NLOS that optimizes hidden reflectance on its voxel representation with our differentiable transient renderer. For the accuracy of transient rendering after optimization, we compare our method against NeTF and the differentiable transient renderer of Plack et al.~\shortcite{plack2023fast}. 

\paragraph{Implementation details.}
We first fit the geometry network to the physics-based initialization (our proposed directional phasor field camera for the virtual domain, and DLCT~\cite{young2020non} for the real domain) and keep it frozen during reflectance optimization. We optimize the material network in two stages: a diffuse stage that estimates albedo, followed by a GGX stage that enables the specular weight and roughness heads. The geometry fitting, diffuse, and GGX stages run for 2,000, 500, and 1,000 iterations, respectively. Further architecture and training details are provided in the appendix.

\subsection{Geometry Initialization}
Figure~\ref{fig:results} compares intensity reconstructions on four captured scenes. Among all optimization-based methods, NeTF is the blurriest because it relies on a simplified forward model and uses a sampling strategy that is not physically accurate (Figure~\ref{fig:sampling}\textbf{a}). SC-NLOS optimizes only parameters of phasor field imaging rather than the hidden scene representation itself, so its reconstruction is bounded by the RSD propagator it calibrates. SC-NLOS++ instead optimizes a voxel representation and recovers sharper support on \textsc{``SU''} and \textsc{Teaser}, but this added freedom is not stable on \textsc{Mannequin \& Letters}.

Data-driven methods face a different challenge. Real measurements are expensive to acquire and cannot be labeled with ground-truth geometry, so such methods must be trained on synthetic data, and simulation-to-real transfer remains unsolved. LPP, the state-of-the-art in this class, is the least stable method in our comparison. It reconstructs \textsc{Statue} and \textsc{Teaser} well, but fails on \textsc{``SU''}.

Phasor field is the sharpest among all physics-based methods because the virtual illumination is exactly a band-pass filter in the frequency domain. Our directional phasor field camera improves on it because the modified attenuation term in Equation~\eqref{eq:directional_phasor_camera} equalizes intensity across depth, so distant structures are no longer suppressed relative to near ones.

\begin{table}[t]
    \centering
    \small
    \setlength{\tabcolsep}{2.2pt}
    \caption{Evaluation of intensity reconstruction and transient rendering after optimization on synthetic data. We mark \textbf{the best} and \underline{the second best}.}
    \label{tab:synthetic_results}
    \begin{tabular}{lcccc}
    \toprule
    Method & PSNR (dB) $\uparrow$ & SSIM $\uparrow$ & LPIPS $\downarrow$ & T-IoU $\uparrow$ \\
    \midrule
    SC-NLOS~\shortcite{choi2023self} & \textbf{14.72} & 0.2415 & 0.6051 & 0.2584\\
    SC-NLOS++                        & 13.59 & 0.2358 & \underline{0.5893} & 0.4414\\
    Ours (virtual domain)            & \underline{14.44} & \textbf{0.3837}  & 0.5920 & \textbf{0.6948}\\
    Ours (real domain)               & 14.40 & \underline{0.3613}  & \textbf{0.5671} & \underline{0.6469} \\
    \bottomrule
    \end{tabular}
\end{table}
\subsection{Reflectance Recovery}
\paragraph{Real data.}
Figure~\ref{fig:ablation} compares the surface intensity recovered after optimization. On \textsc{Bike}, SC-NLOS produces incomplete wheels and a weak central frame, while SC-NLOS++ restores more of the object but retains fragmented responses. Our real-domain result recovers both wheels and a more continuous frame, and our rendered transient histograms match the measurements better, while the baselines show an obvious mismatch in peaks compared to the measurements.

Figure~\ref{fig:materials} further visualizes the decomposed reflectance maps. On \textsc{Teaser}, the real- and the virtual-domain estimates both place the strongest specular response on the disco ball on the middle shelf, while the books and the statue beside it remain almost purely diffuse. This decomposition is consistent with the scene photograph and is obtained without any material supervision. On \textsc{Bike}, our estimate assigns the highest specularity to the pedal, the brightest metal part of the object, and additionally recovers a weaker but spatially coherent specular response along the frame. Although SC-NLOS++ produces blurred albedo and roughness maps, it fails to recover any of the specular part of the bike. 

\paragraph{Synthetic data.}
On the synthetic scene, our recovered surface intensity retains the individual objects and separates their responses more clearly than SC-NLOS and SC-NLOS++ (Figure~\ref{fig:ablation}). The recovered maps in Figure~\ref{fig:materials} reproduce the principal ground-truth material regions: the highly reflective teapot is assigned a stronger specular response, and the other regions remain less specular. Note that the teapot and the ball cannot be fully reconstructed due to the missing cone problem in NLOS imaging~\cite{royo2023virtualmirrors}.

Table~\ref{tab:synthetic_results} reports quantitative comparisons with the baselines. Our method shows significant improvements on the structural and transient overlap metrics, which we attribute to the physically based forward model. PSNR and LPIPS remain comparable across all methods, since the hidden object occupies only a small fraction of the intensity map and every method reproduces the empty background equally well.
\begin{figure}[t]
    \centering
    \includegraphics[width=\linewidth]{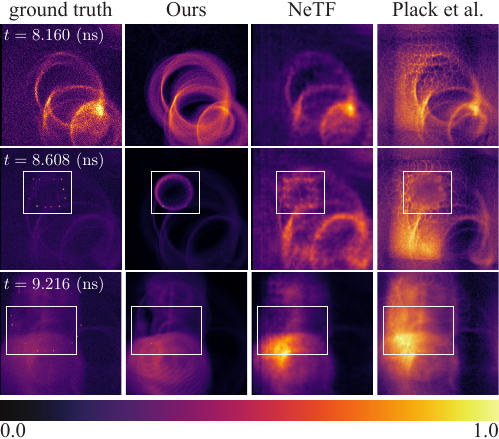}
    \caption{Comparison of transient rendering after optimization on the captured \textsc{Teaser} scene. Each transient volume is normalized once over the complete 3D sequence.}
    \label{fig:transient_slice}
\end{figure}

\subsection{Transient Rendering}
After optimization, we evaluate the proposed renderer in the virtual domain on the captured \textsc{Teaser} scene. Figure~\ref{fig:transient_slice} shows three time slices from the measured transient and the corresponding baseline outputs. NeTF produces temporally diffuse responses and merges nearby wavefronts, whereas Plack et al.~\shortcite{plack2023fast} recover the overall support but introduce spatially broad high-intensity artifacts. Because of the reflectance-aware rendering model, at $8.608$ and $9.216$~ns, our method is able to render specular responses highlighted by the crops, while both baselines fail.

\paragraph{Ablation.}
Table~\ref{tab:sampling_ablation} shows that our method outperforms both baselines on all three metrics with the proposed sampling strategy. However, without it, we rank behind them on RMSE and MAE. We attribute this degradation to the mismatch between the infinitesimally thin sampling surface and the finite temporal support of each histogram bin, which increases the ambiguity of the optimization for our physically constrained model.

\begin{table}[t]
\centering
\small
\setlength{\tabcolsep}{4.5pt}
\caption{Transient comparison on the captured \textsc{Teaser} scene corresponding to Figure~\ref{fig:transient_slice}. T-IoU is computed over the complete transient volume.}
\label{tab:sampling_ablation}
\begin{tabular}{lccc}
\toprule
Method & T-IoU $\uparrow$ & RMSE $\downarrow$ & MAE $\downarrow$\\
\midrule
NeTF~\cite{shen2021NeTF} & 0.6341 & \underline{0.0933} & \underline{0.0501} \\ 
Plack et al.~\shortcite{plack2023fast} & 0.4531 & 0.0951 & 0.0556\\
Ours \textit{w/o} proposed sampling & \underline{0.6589} & 0.1054 & 0.0539\\
Ours (virtual domain) & \textbf{0.7401} & \textbf{0.0415} & \textbf{0.0216}\\
\bottomrule
\end{tabular}
\end{table}

\section{Discussion}
\label{sec:discussion}
We have presented a physically based neural inverse rendering framework that recovers spatially varying reflectance, in addition to geometry, from NLOS transients. However, there are two major limitations. First, we model only a single interaction inside the hidden scene, so inter-reflections between hidden objects are ignored. Malik et al.~\shortcite{malik2025neural} show that neural radiance caching can represent higher-order transport, and the same formulation could in principle be carried into NLOS space; the obstacle is measurement noise, since the multi-bounce residual in a captured NLOS transient is weak relative to the background noise and is therefore hard to fit reliably. Second, as our ablation shows, the sampling strategy largely determines how well a physically based renderer can be optimized. Our proposed sampling is designed around a time-resolved histogram, and we expect other imaging modalities, such as electron microscopy or the hidden regions encountered in autonomous driving, to call for sampling strategies built around their own measurements.
\paragraph{Acknowledgment}
This work was supported in part by the National Nature Science Fundation of China (62375233, 62302423), Shenzhen Pivot Funding (2024TC0036) and Science and Technology Program ZDSYS20211021111415025.
\bibliography{aaai2027}


\end{document}